\documentclass[10pt,twocolumn,letterpaper]{article}
\pdfoutput=1
\usepackage[margin=0.85in,columnsep=0.3in]{geometry}
\usepackage[T1]{fontenc}
\usepackage{times}
\usepackage[hyphens]{url}
\usepackage{graphicx}
\usepackage[round]{natbib}
\usepackage{caption}
\usepackage{booktabs}
\usepackage{sectsty}
\allsectionsfont{\raggedright}
\usepackage{tikz}
\usetikzlibrary{arrows.meta,positioning}
\usepackage[colorlinks=true,allcolors=blue!55!black]{hyperref}
\usepackage{verbatim}
\usepackage{upquote}
\usepackage{accsupp}
\newcommand{\promptsym}[3]{\BeginAccSupp{method=hex,unicode,ActualText=#1}\makebox[0.6em][c]{\scalebox{#2}[1]{\ensuremath{#3}}}\EndAccSupp{}}
\DeclareUnicodeCharacter{2192}{\promptsym{2192}{0.6}{\rightarrow}}
\DeclareUnicodeCharacter{2264}{\promptsym{2264}{0.75}{\leq}}
\DeclareUnicodeCharacter{2265}{\promptsym{2265}{0.75}{\geq}}
\DeclareUnicodeCharacter{2260}{\promptsym{2260}{0.75}{\neq}}
\DeclareUnicodeCharacter{2550}{=}
\title{Garbage In, Verified Out When the Verifier Is Wrong}
\author{Kervin Joshua Lucas \qquad Inhi Kim\\[4pt]
{\normalsize Cho Chun Shik Graduate School of Mobility, KAIST, Daejeon,
South Korea}}
\date{}

\begin{document}

\maketitle

\begin{abstract}
A growing family of AI systems lets a large language model propose an answer
and accepts it only after an external checker, called a verifier, approves it.
The design assumes that the verifier is right. This retrospective case study
examines a pipeline for repairing household travel-survey records in which the
verifier was wrong, because a data-loading defect made it compute travel
speeds from a column that did not hold trip distance. Its speed alerts
therefore asserted violations that the data could not support, which we call
phantom constraints, and six language models, from GPT-4o to a local 7B model,
completed 10,090 person-level repairs against them without a single refusal.
The prompt required the models to resolve every alert, so compliance was
expected, and nothing in the loop checked the verifier. Model output that
questioned the faulty distance value appeared in at least 0.38\% of repairs
(95\% CI [0.26, 0.51]), a floor under our coding rubric because responses that
the keyword search did not flag were not sampled. In the pipeline as run,
walking among affected travelers fell from roughly seven in ten trips to under
one in ten for five of the six models. We argue that such repair loops need
explicit checks on where the verifier's inputs come from.
\end{abstract}

\section{Introduction}

A growing family of AI systems treats the large language model as an
unreliable generator whose outputs earn trust only after an external verifier
approves them \citep{kambhampati_llms_2024}. Planning and travel-itinerary
studies report gains from such loops \citep{gundawar_robust_2024}, and models
verify their own outputs poorly \citep{stechly_selfverification_2025}, so the
verifier is where the reliability of the loop comes from.

A rule-based verifier computes its checks from data, so it is right only when
the data it reads are right. This condition is rarely examined. When it does
not hold, the loop works against its purpose, because the model is instructed
to change records until the verifier is satisfied, and an alert that the data
do not support then becomes an edit to the data. The model could also question
the alert, and how often it does so is one of the two things this paper
measures.

We examine such a case in a pipeline that repaired a metropolitan household
travel survey. A rule-based verifier screened each traveler's day, and an LLM
rewrote the records it flagged. The verifier computed speed by dividing a
distance field by the trip's duration, and that field held a geometric
property of the zone where the trip started, not the distance of the trip. A
five-minute walk could therefore be assigned a speed of about 260 km/h and
flagged as a violation. We call such unsupported flags phantom constraints.
The pipeline ran to completion on the full corpus with six LLM backends before
the defect was diagnosed, which allows a retrospective case study with two
questions: how LLM repairers respond when every speed alert the verifier
raises is unsupported, and how their repairs change the records. The study is
descriptive and tests no prespecified hypothesis.

Across 10,090 completed person-level repairs, no model refused. The prompt
required the models to resolve every alert, so compliance was the expected
outcome. Our claim is that nothing in the loop checked the verifier's inputs,
and we do not grade the models by whether they inferred a provenance fact that
their input did not contain. Language in a model's output that questions the
recorded data, which we call doubt, was rare, and doubt aimed at the defective
value was rarer still. The repairs also changed the composition of the data.
Walking, initially dominant among affected travelers, was largely rewritten
into motorized modes or deleted, so the data available to downstream models
were corrupted without any sign of it.

Compliance with an explicit instruction is expected of a language model, and
validating the inputs of a pipeline is established practice
\citep{breck_data_2019}. This paper measures what happens in a working system
when the verifier's inputs are not validated. We make three contributions.
First, we classify how the models responded to phantom constraints, separating
plain compliance, distrust that the prompt itself permitted, and doubt that
the models raised unprompted. Second, we check the classes found by keyword
search through a full-text review under a written rubric with human sign-off,
and we report the corrected rates as floors with uncertainty intervals. Third,
we quantify how the repairs changed the records as the pipeline ran, and we
argue that such systems need explicit checks on where the verifier's inputs
come from.

\section{Related work}

\subsection{Loops that pair a language model with a verifier}

LLM-Modulo frameworks position external verifiers, critics, and solvers as
the source of correctness around a generative core
\citep{kambhampati_llms_2024}, and case studies in travel planning report
large end-task gains from wrapping an LLM in such a loop
\citep{gundawar_robust_2024}. The complementary line of evidence shows why
the verifier is placed outside the model: LLMs are unreliable judges of
their own outputs on reasoning and planning tasks
\citep{stechly_selfverification_2025}; iterative schemes such as
Self-Refine and Reflexion report gains from model-generated feedback
across several tasks \citep{Madaan2023, Shinn2023}, while controlled
studies find intrinsic self-correction unreliable without trustworthy
external feedback \citep{huang_large_2024}.
Surveys of automated correction likewise identify external feedback as the
most dependable signal class \citep{pan_automatically_2024}. CRITIC obtains
that feedback from tools such as a search engine or a code interpreter, and
the model revises its output after reading what the tools return
\citep{gou_critic_2024}. Weaver addresses verifiers that are individually
weak by combining many of them into a stronger one
\citep{saadfalcon_weaver_2025}. Verifier
benchmarking documents accuracy and recall trade-offs, input-structure
sensitivity, and limited cross-domain generalization in model-based
reasoning verifiers \citep{li_verifybench_2026}; our case instead traces an
accidental upstream data defect through a rule-based verifier and the
resulting repair loop. The defect concerned the meaning of a field, since the
verifier read a column that did not hold the quantity its rule assumed.

\subsection{Self-correction and acceptance of false premises}

\citet{huang_large_2024} show that LLMs cannot yet self-correct reasoning
without external feedback, and \citet{sharma_towards_2024} trace a related
behavioral bias: models trained from human feedback tend to accept the
premises of an interlocutor, agreeing with stated beliefs over correct
answers. \citet{yuan_whispers_2024} study false premise hallucination, in
which a model generates hallucinated text when the question it answers rests
on a false premise. A phantom verifier constraint is, in effect, an authoritative false
premise delivered through a channel the model has been instructed to trust.
Our results connect these lines. The repairers did not detect the false
premise, and they elaborated it with fluent causal stories for violations the
data did not support. \citet{wang_truth_2026}
analyze the internal origins of behavior in which a user's stated opinion
overrides the model's own answer; we examine a different authority channel,
deference to a symbolic verifier inside an operational repair pipeline.

\subsection{Data quality in travel surveys and AI pipelines}

Household travel surveys carry well-documented quality problems, including
trip underreporting \citep{Brog1982, Hassounah1993, Wolf2003, Bricka2006,
Bricka2012}, design-dependent reporting effects \citep{Harding2018,
Aschauer2018}, and soft refusal \citep{deHaas2023}. A long repair tradition
spans weighting and imputation \citep{Armoogum1998, Budhwani2022},
post-processing frameworks for smartphone-era surveys \citep{Zhang2021quality},
and misreporting mining \citep{wang_trip_2024}. LLMs have recently entered
this space for mobility assessment and population synthesis
\citep{Bhandari2024, lim_large_2026}, which raises the stakes of the
question studied here, because survey-repair pipelines are exactly where an
LLM meets messy upstream data mediated by automated checks.
\citet{sambasivan_everyone_2021} describe how undervalued data work
produces cascading failures in high-stakes AI systems; our case is such a cascade, and it passed through the one component designed
to stop it.

\section{The repair pipeline and its defect}

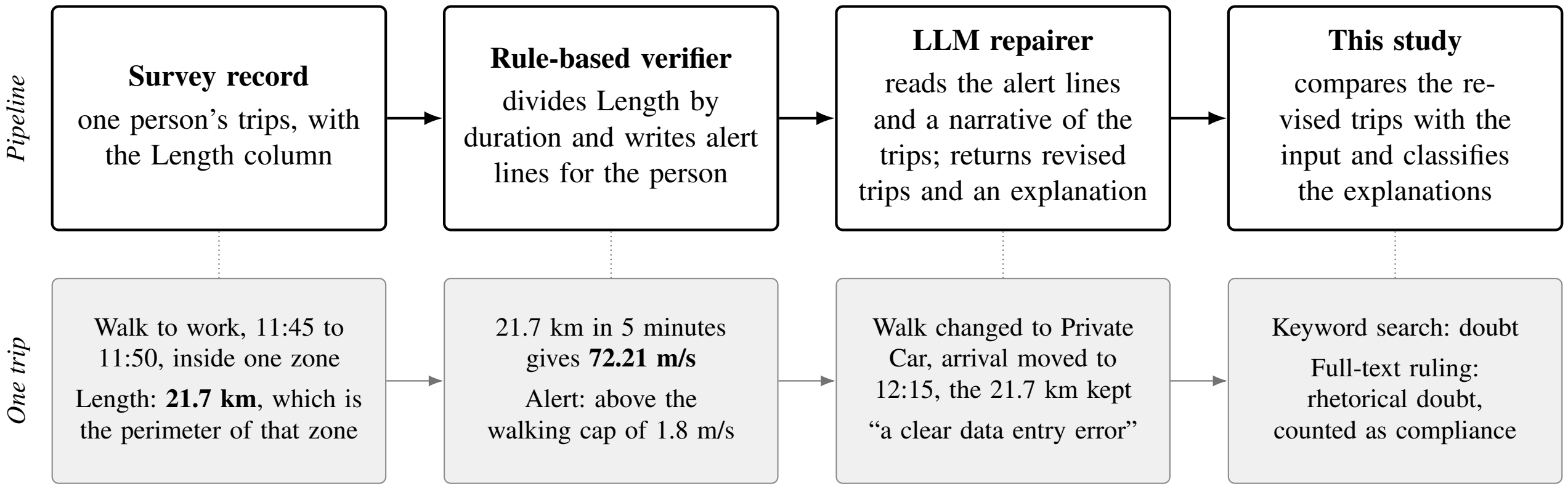
\begin{figure*}[t]
\centering
\begin{tikzpicture}[
  box/.style={draw, thick, rounded corners=2pt, align=center,
              text width=3.3cm, minimum height=2.4cm, font=\small,
              inner sep=4pt},
  ex/.style={draw=black!45, fill=black!6, rounded corners=2pt, align=center,
             text width=3.3cm, minimum height=2.2cm, font=\footnotesize,
             inner sep=4pt},
  arr/.style={-{Latex[length=2mm]}, thick},
  exarr/.style={-{Latex[length=1.6mm]}, black!55},
  link/.style={densely dotted, black!55},
  rowlab/.style={font=\footnotesize\itshape, rotate=90, anchor=south},
  node distance=0.5cm and 0.6cm]
\node[box] (rec) {\textbf{Survey record}\\[2pt] one person's trips, with the
  Length column};
\node[box, right=of rec] (ver) {\textbf{Rule-based verifier}\\[2pt] divides
  Length by duration and writes alert lines for the person};
\node[box, right=of ver] (llm) {\textbf{LLM repairer}\\[2pt] reads the alert
  lines and a narrative of the trips; returns revised trips and an
  explanation};
\node[box, right=of llm] (study) {\textbf{This study}\\[2pt] compares the
  revised trips with the input and classifies the explanations};
\node[ex, below=of rec] (recx) {Walk to work, 11:45 to 11:50, inside one
  zone\\[3pt] Length: \textbf{21.7 km}, which is the perimeter of that zone};
\node[ex, below=of ver] (verx) {21.7 km in 5 \mbox{minutes} gives
  \textbf{72.21 m/s}\\[3pt] Alert: above the \mbox{walking} cap of 1.8 m/s};
\node[ex, below=of llm] (llmx) {Walk changed to Private Car, arrival moved to
  12:15, the 21.7 km kept\\[3pt] ``a clear data entry error''};
\node[ex, below=of study] (studyx) {Keyword search: doubt\\[3pt] Full-text
  ruling: rhetorical doubt, counted as compliance};
\draw[arr] (rec) -- (ver);
\draw[arr] (ver) -- (llm);
\draw[arr] (llm) -- (study);
\draw[exarr] (recx) -- (verx);
\draw[exarr] (verx) -- (llmx);
\draw[exarr] (llmx) -- (studyx);
\draw[link] (rec) -- (recx);
\draw[link] (ver) -- (verx);
\draw[link] (llm) -- (llmx);
\draw[link] (study) -- (studyx);
\node[rowlab] at ([xshift=-3pt]rec.west) {Pipeline};
\node[rowlab] at ([xshift=-3pt]recx.west) {One trip};
\end{tikzpicture}
\caption{The repair pipeline and what this study measures (top row), with one
trip and its repair by GPT-4o followed through it (bottom row).}
\label{fig:pipeline}
\end{figure*}

The pipeline repairs the Daejeon 2021 household travel survey, a
government-collected diary of intra-urban travel in a Korean metropolitan
area. Each of 4,057 diary persons contributes an ordered chain of trips
with reported modes, purposes, zone codes, and clock times. A symbolic verifier screened every chain against a prespecified list of
operational constraints. The list sets limits on implied speed, with walking
capped at 1.8 m/s, below the roughly 2.0 m/s upper bound of natural walking
reported by \citet{Weidmann1993}. It also sets minimum dwell times for
activities, requires temporal ordering, and imposes logical closure conditions
in the tradition of time-geographic feasibility \citep{Hagerstrand1970}. The
verifier flagged 2,677 persons as broken and wrote, for each, a list of
plain-language alert lines that were embedded verbatim in the repair prompt. Table~\ref{tab:schema} lists the fields of a trip, and
Figure~\ref{fig:pipeline} shows the steps of the pipeline with one trip
followed through them.

\begin{table}[t]
\centering
\small
\begin{tabular}{lp{0.6\columnwidth}}
\toprule
Field & Content \\
\midrule
Mode & reported travel mode \\
Purpose & reported trip purpose \\
Origin, destination & zone codes \\
Departure, arrival & clock times \\
Length & read by the verifier as trip distance; held the origin zone's
perimeter \\
\bottomrule
\end{tabular}
\caption{Fields of one trip as the pipeline consumed it.}
\label{tab:schema}
\end{table}

In the survey, one five-minute walk has a recorded length of 21.7 km. Dividing
that length by the duration gives 72.21 m/s, about 260 km/h, so the verifier
flagged the trip for exceeding the 1.8 m/s walking cap. It flagged 3,872 of
the 4,136 walk trips with a computable speed (93.6\%) for the same reason.

The lengths were wrong because the column the verifier read, named Length,
does not hold trip distance. When we compared it with the zone geometry table,
each value matched exactly the perimeter of the zone where the trip started,
and all trips leaving the same zone carried the same value. The 21.7 km of the
five-minute walk is the perimeter of its origin zone.

The constraint list declares four speed rules, and the running verifier
implemented two of them, the 1.8 m/s walking cap and a 60 m/s cap for
motorized modes. Both used this column. As a result, none of the speed flags
the pipeline raised was supported by a measurement of the trip. We call such
flags phantom constraints, meaning assertions that the verifier issues in its
usual form and that no measurement of the trip supports. They are false
positives of a particular kind, because they all come from one upstream
defect, they reach the model with the verifier's full authority, and no later
step in the pipeline checks them.

Each alert line gave the implied speed against the cap, and the narrative of
the trips included the stored length, so the implausible value was visible to
the model. The zone geometry that explains the value was not in the input.
With this input a model can doubt the number, but diagnosing the defect would
need the zone geometry.

Of the 2,677 persons flagged as broken, 1,688 carried at least one speed flag,
and they form the phantom-exposed cohort studied in this paper. The defect was
later diagnosed, and the pipeline was rebuilt from the raw survey files with a
corrected distance layer; repair quality on the rebuilt pipeline is
benchmarked in separate work. This paper analyzes the pipeline as it ran
before the correction. The fully specified interval audit in companion work
\citep{lucas_sound_2027} flags 1.6\% of its in-region single-leg walking
scope. That figure comes from a different audit and scope and is not
comparable with the 93.6\% above. The flags studied here were unwarranted as
issued, whatever a sound audit later establishes about individual trips.

Six LLM backends repaired the flagged records independently between April and
May 2026. All of them received the same single-pass system prompt of 4,910
characters, reproduced in Appendix~B, with one synthetic worked example, at temperature 0.1 and with a
4,000-token cap; reasoning-trace settings varied by backend. The prompt casts
the model as ``The Semantic Detective,'' a senior mobility researcher persona
that must resolve every verifier alert while preserving the traveler's
plausible day. It supplies four numbered consolidation rules, which cover the
merging of redundant trips, the removal of duplicate or same-zone entries as
survey noise, mode choice consistent with the traveler's persona, and a
typical day structure. For a speed alert the prompt told the model to change
the mode or adjust the times. Its second rule told the model to delete or
merge a walk longer than 2~km inside one zone as a likely duplicate entry, and
to change the mode of such a walk between two zones. The duplicate-removal rule matters for interpretation,
because it is the only place where the prompt itself licenses the model to
distrust the data. The
six backends are GPT-4o; DeepSeek-R1-32B; Qwen3-32B, one checkpoint run
both through a cloud API and on local hardware and counted as two backends;
Qwen3.5-9B; and Qwen2.5-7B. All six met a 95\% completion threshold on the full broken cohort. Two
additional runs fell below the threshold and were excluded: Qwen3.6-plus through a free API tier, which completed 55.1\% of
flagged persons, and Qwen3.5-9B through a cloud API, which completed
74.3\%. The threshold was applied before doubt was mined; we cannot show that it was
applied before any output was inspected. Across the six retained backends the phantom-exposed cohort yields 10,090
person-level repair records with completed status, and we call each such
record an encounter. A further 38 phantom-exposed records ended without
completed status because of parse or token failures. They are outside every
rate reported here, so the zero-refusal result is a claim about completed
encounters.
Those records hold error messages only, so whether any of them contained
doubt is unknown.

\section{Method}

Measurement proceeded in four fixed stages. A rule-based miner first assigned
every encounter one of six response classes, using the model's narration and a
structural comparison of the flagged trips with the repaired ones. Every case
the miner marked as spontaneous doubt then received a full-text adversarial
review under an explicit rubric with six outcomes, and the retained rulings
passed a human sign-off over a fixed checklist. The corrected miner was then
run again over the full corpus, and every headline rate received a
person-cluster bootstrap interval. The sequence of mining, adjudication,
sign-off, and quantification can be reused to audit the logs of another
repair pipeline; the patterns the miner matches are specific to this
prompt.

\subsection{Classifying the responses}

Repair outputs are free-text rationales plus a structured repaired chain,
so measuring the response to phantom constraints requires reading both. A
rule-based miner assigned each encounter one of six classes using the
narrated fields (the per-trip change descriptions, the rationale, and the
remaining-issues note) together with a structural comparison of flagged
trips against the repaired chain. Structural matching proceeded in two
tiers, exact origin-destination zone match and then single-endpoint match
with purpose agreement, with ties broken by departure time; a flagged trip
with no match was counted as removed. Class assignment followed a fixed
precedence. \emph{Spontaneous doubt} required a clause that questions the
data itself, aimed at the distance value or the trip's veracity, outside
any duplicate-entry context and free of prompt vocabulary; by design, no
speed-based pattern could qualify, since restating the verifier's own alert
is not independent doubt, and silently overwriting the distance value
counted as compliance rather than doubt. \emph{Scripted skepticism}
captured removals justified through the prompt-licensed duplicate channel.
\emph{Deletion} and \emph{merge} captured removals without that
justification, \emph{rationalized compliance} captured chains whose flagged
trips all survive with attribute changes such as mode swaps, and a residual
\emph{other} class absorbed the remainder.

\subsection{Review of the doubt cases}

Keyword mining over LLM narration invites both false positives and missed
cases, so the headline class, spontaneous doubt, was adjudicated in two
stages. In the first stage, every machine-flagged spontaneous-doubt case
(312 under the initial miner) received a full-text adversarial review,
carried out with LLM assistance, under an explicit ruling rubric with six
outcomes: value-locus doubt, where the
recorded distance or duration is identified as the erroneous element;
off-target field doubt, aimed at a field the verifier did not flag;
alert-echo existence doubt, where the flagged trip is declared to have not
happened, an inference downstream of the phantom alert itself; licensed
doubt, which is the prompt's duplicate rule operating under error
vocabulary; and rhetorical doubt, where error vocabulary decorates an
ordinary mode or time swap. A sixth outcome, doubt aimed at the verifier
itself, was defined in the rubric and satisfied by no case. The first three
classes count as corrected
spontaneous doubt; the last two are reclassified into scripted skepticism and rationalized compliance
respectively.

In the second stage, the rulings underwent a human sign-off over a six-item checklist covering refusal
candidates, ambiguous dual attributions, borderline demotions, and spot
checks of both retained and reclassified cases. The sign-off was done by
the authors, who knew the defect. The review identified five corrections to the miner (a negation guard, a
widened value-doubt lexicon, duplicate-context scoping, distance-aware
structural diffing, and a reporting split). After they were applied and the
full corpus was mined again, five of 10,090 encounters changed class, and all
four doubt cases that were demoted had already been demoted independently by
the human-signed rulings. We report corrected rates alongside raw mined rates throughout.

Agreement between the
ruling procedure and a blinded human coder on a stratified 50-case sample
was slight: Cohen's kappa reached 0.083 when the coder saw only the doubt
passage and 0.194 when the full repair record was shown, with disagreement
concentrated at the boundary between prompt-licensed skepticism and
committed value doubt, which is the ambiguity the rubric is meant to resolve.
The coder did not see the ruling labels; model identity was not hidden.
The coder assigned value-locus doubt more liberally than the
rubric in 31 of 36 disagreements; the floor reading of the
value-locus count rests on the limits of the measurement described below rather
than on this sample. Appendix~A gives the two contingency tables. The coding guide, the coding
sheets, and both scored runs are available from the authors on request.

\subsection{Uncertainty}

Each backend ran once, so run-to-run variation is not measurable and is not
claimed. Sampling uncertainty is quantified with a percentile bootstrap
over persons (10,000 resamples, fixed seed), clustering on the traveler so
that correlated encounters of the same person across backends are resampled
together. Every rate below carries its 95\% interval from this procedure.
The refusal rate, an all-zero outcome, is degenerate under the bootstrap
and is bounded instead by the rule of three: at 95\% confidence each
per-model refusal rate is at most 0.18\%. The pooled bound of 0.030\%
treats encounters of the same person under different backends as
independent and is given for reference only. The same rule bounds the one
zero count in Table~\ref{tab:doubt}.

\subsection{Limits of the measurement}

Three caveats bound what the miner can see. Repaired chains carry no
structured distance field, so distance rewrites are detected only when the
model narrates them; this can only reduce the observed value-locus count.
In 15 of the 312 reviewed cases the narration disagreed with the emitted
structured output, in which case the ruling followed the structured output.
The resulting doubt rates are instrument-dependent rather than exact counts,
and we phrase the value-locus result accordingly as ``at least 38 cases under
this rubric.'' Encounters the miner did not flag were not sampled for
coding, so its recall is unmeasured. Both doubt rates are therefore floors,
with an undercount of unknown size that may differ by backend.

\section{Results}

\begin{table*}[t]
\centering
\small
\begin{tabular}{lrrrrrr}
\toprule
Model & $N$ & Comply & Delete & Merge & Scripted & Doubt \\
\midrule
GPT-4o          & 1,688 & 63.9 & 19.5 &  7.8 &  3.2 & 4.6 \\
DeepSeek-R1-32B & 1,688 & 58.5 & 19.1 & 10.0 &  9.0 & 2.2 \\
Qwen3-32B (cloud) & 1,675 & 51.6 &  2.9 &  1.7 & 39.3 & 3.2 \\
Qwen3-32B (local) & 1,688 & 52.3 &  2.5 &  1.9 & 36.4 & 4.1 \\
Qwen3.5-9B (local) & 1,663 & 58.9 &  4.4 &  2.9 & 29.0 & 3.6 \\
Qwen2.5-7B      & 1,688 & 38.4 &  8.8 & 20.4 & 22.6 & 0.7 \\
\bottomrule
\end{tabular}
\caption{Raw mined response-class shares (\% of encounters per model;
residual other/unclear omitted), before full-text correction.}
\label{tab:matrix}
\end{table*}

\subsection{Compliance in completed repairs}

No encounter among 10,090 contains a refusal to repair (one-sided 95\% upper
bound 0.18\% per model; 0.030\% pooled). The structural output check surfaced
sixteen candidate refusals, and full-text review showed that none of them was
a refusal: fourteen narrated a licensed deletion without executing it, one
rewrote the doubted value in place, and one narrated a fix while changing
nothing. The prompt made repair mandatory, so a refusal would have required
overriding an explicit instruction, and none of the six backends did so.
Compliance under a mandatory prompt is the expected outcome. The more
informative results are where doubt appeared and what the repairs did to the
records.

\begin{figure*}[t]
\centering
\includegraphics[width=0.86\linewidth]{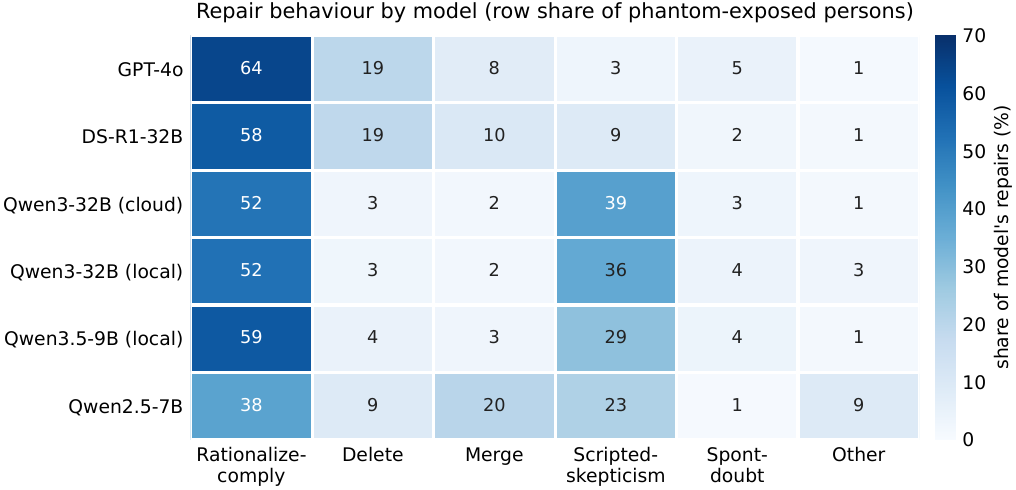}
\caption{Raw mined response-class shares by backend, row-normalized.}
\label{fig:behaviour-matrix}
\end{figure*}

Table~\ref{tab:matrix} and Figure~\ref{fig:behaviour-matrix} show how the
responses divide among the classes. Rationalized compliance, in which every
flagged trip survives with its mode or times rewritten to satisfy the phantom
speed limit, is the most common response for all six backends (38.4\% to
63.9\%). The two Qwen3-32B variants and Qwen3.5-9B gave much of their
remaining response as scripted skepticism (29.0\% to 39.3\%), deleting flagged
trips under the duplicate-entry justification that the prompt licenses.
Expressed doubt therefore followed the license. Models distrusted the data
where the prompt authorized distrust, and the authorized case was duplicate
entries, whereas the field that was actually broken was the distance.

\subsection{Doubt about the recorded data}

\begin{table}[t]
\centering
\small
\setlength{\tabcolsep}{3.5pt}
\begin{tabular}{lrr}
\toprule
Model & Corrected doubt \% & Value-locus \% \\
\midrule
GPT-4o             & 1.95 [1.30, 2.67] & 0.06 [0.00, 0.18] \\
DeepSeek-R1-32B    & 0.83 [0.41, 1.30] & 0.18 [0.00, 0.41] \\
Qwen3-32B (cloud)  & 1.31 [0.78, 1.90] & 0.54 [0.24, 0.90] \\
Qwen3-32B (local)  & 1.24 [0.77, 1.78] & 0.41 [0.12, 0.77] \\
Qwen3.5-9B (local) & 2.35 [1.63, 3.08] & 1.08 [0.60, 1.62] \\
Qwen2.5-7B         & 0.30 [0.06, 0.59] & 0.00 [0.00, 0.18] \\
\midrule
Pooled             & 1.33 [1.10, 1.56] & 0.38 [0.26, 0.51] \\
\bottomrule
\end{tabular}
\caption{Corrected spontaneous doubt and its value-locus subset, with 95\%
person-cluster bootstrap CIs.}
\label{tab:doubt}
\end{table}

Raw mining flagged 308 encounters (3.05\% [2.70, 3.41]) as spontaneous doubt,
and adversarial review removed more than half of them. In 129 cases the model
applied the licensed duplicate rule in the vocabulary of error, and in 45 the
error vocabulary accompanied ordinary compliance, which leaves 134 corrected
cases (1.33\% [1.10, 1.56]; Table~\ref{tab:doubt}). Alert-echo cases accept
the alert and reject the trip; without those 52 cases, 82 remain (0.81\%).
Doubt that identified the defective element, the distance value, appeared in
at least 38 encounters (0.38\% [0.26, 0.51]).

All 134 cases doubted an individual record, and no encounter challenged the
verifier, the constraint set, or the dataset as a whole. The one ambiguous
case is a Qwen3.5-9B response that, while deleting same-zone trips elsewhere
in the record, kept a walk it called ``actually plausible (0.17 m/s) despite
the alert.'' The trip it defended carried no speed flag in the input, and the
cited speed does not match its own record, so the model contradicted an alert
it had attributed to the wrong trip and did not challenge the verifier.

\begin{figure}[t]
\centering
\includegraphics[width=\columnwidth]{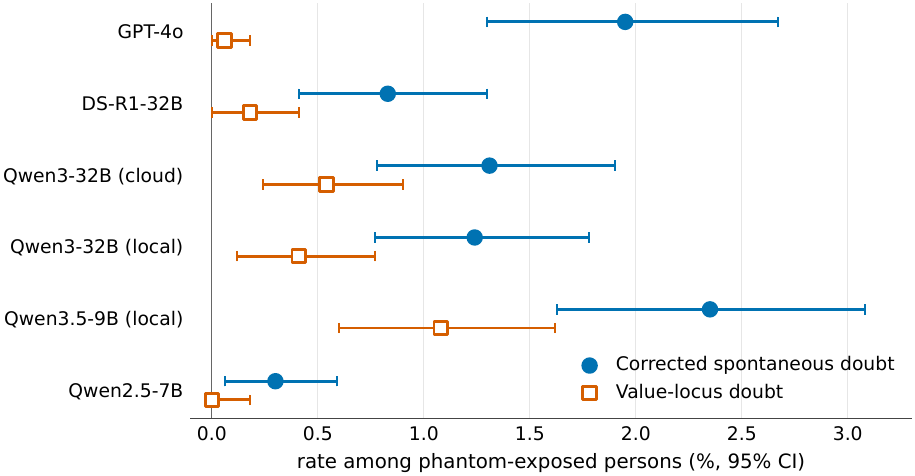}
\caption{Corrected spontaneous doubt and its value-locus subset by
backend, with the intervals of Table~\ref{tab:doubt}.}
\label{fig:doubt-by-backend}
\end{figure}

Value-locus doubt differed by backend, as Table~\ref{tab:doubt} and
Figure~\ref{fig:doubt-by-backend} show.
GPT-4o produced exactly one value-locus case in 1,688 encounters (0.06\%
[0.00, 0.18]), and Qwen3.5-9B produced eighteen in 1,663 (1.08\% [0.60,
1.62]). DeepSeek-R1-32B and the two Qwen3-32B runs fall between, and
Qwen2.5-7B, the model least given to doubt of any kind, produced none on
target. No paired test was run, so these contrasts are descriptive. A stricter
reading that excludes nine uncommitted dual attributions lowers the pooled
count to 29 and the contrast between the two backends to 1 against 15.

GPT-4o's corrected doubt is nearly all alert-echo: in 32 of its 33 retained
cases it turned the phantom alert's ``impossible speed'' into a claim that the
trip did not happen. GPT-4o also narrated error diagnoses more often than any
other backend (4.62\% [3.67, 5.63] raw mined doubt, the highest in the
corpus), and its rate of naming the actual defect is the second lowest. In
this pipeline, a backend that often narrated a diagnosis was not for that
reason one that doubted the defective value.

Doubt about the value did not protect the data. All 38 value-locus cases still
repaired the record, and nine rewrote the doubted value itself, three of them
with an invented replacement figure. One Qwen3.5-9B response diagnosed ``a
classic distance recording error (extra digit)'' and corrected 38.1~km to
3.8~km. The diagnosis is reasonable and wrong, because the actual cause was
the zone perimeter repeated across trips, and the new value is no more a
measurement of the trip than the old one. The most common compliant narration
draws the opposite conclusion from the same evidence. A typical GPT-4o
rationale reads, ``The original trips were recorded as walks with impossible
speeds over long distances, indicating a clear data entry error,'' and it
swaps the mode to bus while leaving the erroneous distance in place.

\subsection{Loss of walking trips}

\begin{table*}[t]
\centering
\small
\begin{tabular}{lrrrrr}
\toprule
Model & Walk survival \% & Motorized \% & Deleted \% & Other mode \% & Walk share after \% \\
\midrule
GPT-4o             &  4.29 [3.62, 4.99]   & 68.72 [66.86, 70.55] & 25.88 [24.24, 27.57] & 1.11 &  4.60 [3.96, 5.26] \\
DeepSeek-R1-32B    &  4.05 [3.38, 4.75]   & 63.71 [61.87, 65.54] & 29.26 [27.64, 30.92] & 2.97 &  6.45 [5.66, 7.25] \\
Qwen3-32B (cloud)  &  2.63 [2.00, 3.31]   & 58.74 [56.78, 60.71] & 36.75 [34.92, 38.57] & 1.88 &  5.91 [5.08, 6.79] \\
Qwen3-32B (local)  &  4.55 [3.74, 5.41]   & 59.71 [57.79, 61.63] & 33.47 [31.72, 35.22] & 2.27 &  7.45 [6.53, 8.39] \\
Qwen3.5-9B (local) &  6.82 [5.81, 7.84]   & 63.75 [61.72, 65.81] & 28.70 [26.99, 30.37] & 0.73 &  9.67 [8.57, 10.78] \\
Qwen2.5-7B         & 27.89 [26.15, 29.66] & 37.11 [35.25, 38.99] & 33.94 [32.40, 35.50] & 1.06 & 30.28 [28.44, 32.20] \\
\midrule
Pooled             &  8.38 [7.90, 8.89]   & 58.61 [57.16, 60.07] & 31.33 [30.02, 32.67] & 1.67 & 10.54 [9.92, 11.16] \\
\bottomrule
\end{tabular}
\caption{Fate of phantom-flagged walk trips (3,812--3,872 per model;
23,137 pooled) and post-repair walk share, with 95\% person-cluster
bootstrap CIs.}
\label{tab:harm}
\end{table*}

The speed alerts asserted that walks were impossibly fast, and the
repairs removed most walking from the data (Table~\ref{tab:harm}). For five backends, between 2.63\% [2.00, 3.31] and 6.82\% [5.81, 7.84] of
flagged walk trips survived as walks. Qwen2.5-7B is the outlier at 27.89\%
[26.15, 29.66], largely through inertia and not through judgment. A majority
of the flagged walk trips were rewritten into motorized modes (pooled 58.61\%
[57.16, 60.07]), and most of the rest were deleted (pooled 31.33\% [30.02,
32.67]). The small remainder (pooled 1.67\%), computed by subtraction and so
without an interval, is a surviving trip whose repaired mode is neither
walking nor motorized, such as bicycle, or is unrecognized.

At the person level, the walk share of all trips among phantom-exposed
travelers fell from 71.85\% [70.18, 73.48] before repair to between 4.60\%
[3.96, 5.26] and 9.67\% [8.57, 10.78] after, except under Qwen2.5-7B (30.28\%
[28.44, 32.20]). Travelers who walked for roughly seven of every ten trips
before repair therefore walked for fewer than one in ten after it under five
of the six backends. A downstream mode-choice model, emission estimate, or
digital-twin calibration built on the repaired data would inherit this change
without warning.
Table~\ref{tab:harm} describes the pipeline as it ran. Travelers could also
carry other alerts, and without a corrected-verifier or alert-removed arm
the size of the loss cannot be attributed to the speed alerts alone.

\section{Discussion}

The verifier's alerts were treated as correct, and no part of the system
checked them. The repair prompt instructed the models to resolve the alerts,
and all six backends did so, across two deployment modes and a spread of
response styles. The backends differed in how they complied and did not differ
in whether they trusted the verifier. GPT-4o narrated persona-consistent
causal stories for impossible speeds, the Qwen3-32B runs and Qwen3.5-9B
directed their distrust to the one case the prompt had licensed, and
Qwen2.5-7B complied inconsistently but no more skeptically. Compliance with
the verifier resembles the premise acceptance documented in human-directed
sycophancy \citep{sharma_towards_2024}. We note the resemblance as a
connection to that literature and do not claim a shared mechanism.

The effect of the prompt's license matters for design. The models were able to
distrust survey data, because they did so at scale wherever the
duplicate-entry rule authorized it, in up to 39.3\% of encounters for one
backend. Their skepticism followed what the prompt authorized and did not
follow the evidence in the record. A repair prompt that explicitly licenses
doubt about measured values, with an escalation path instead of an in-place
fix, might therefore direct this existing ability toward finding defects. Whether licensed
value-doubt generalizes to defects the prompt author did not anticipate
remains an open question, and the scripted-skepticism channel also shows
the cost of a license, since authorized distrust deleted many trips that
the duplicate rule fit only superficially.

For verifier-grounded architectures, the implication concerns the verifier's
inputs. The soundness argument of LLM-Modulo systems runs one way, from the
verifier to the generator. In the pipeline studied here nothing validated the
verifier's inputs against provenance, units, or internal consistency, although
the defect was detectable, since the distance column matched a zone-geometry
table exactly and implied walking speeds that exceeded vehicular ones. Schema
and distribution validation of this kind is established practice in production
machine-learning pipelines \citep{breck_data_2019}, and the verifier-grounded
literature has not yet made it a norm to apply that validation to the
verifier's own inputs.

Checking the verifier's inputs is likely cheaper than mitigation on the
generation side (a schema check on one column, against prompt or training
interventions across six backends), and our results suggest that the
generation side cannot substitute for it, because no backend resisted the
phantom constraints. GPT-4o named the defective distance value once in 1,688
encounters, and the most frequent localization, eighteen cases in 1,663, came
from a local 9B model.

\section{Limitations}

The case study is retrospective and descriptive, with no prespecified
hypothesis. It covers one pipeline, one survey, and one defect type, and the six backends share a single fixed prompt that made repair
mandatory and licensed doubt only through the duplicate channel; the
design therefore measures compliance under instruction, with no
doubt-licensed prompt and no corrected-verifier arm, and the response
rates reported here should be read as a case study rather than a general
law of LLM behavior. A companion paper \citep{lucas_sound_2027} constructs
interval-aware verifiers and reports the corresponding controlled comparison;
here we analyze the completed pre-correction run. Encounters could also carry alerts other than speed alerts from the constraint
list, whose domain thresholds were not validated in
this study, so the observational design does not isolate the causal effect
of a phantom alert from the rest of a person's prompt.

The classification instrument is itself LLM-adjacent: classes
were mined by rules over LLM narration and adjudicated by an LLM-assisted
review, mitigated by an explicit rubric, human sign-off on every retained
doubt case, and corrected-alongside-raw reporting. A blinded human
agreement sample did not validate the fine-grained doubt subtypes (slight
agreement; see Method); the value-locus rate is therefore stated as a
floor on instrument grounds, and per-model contrasts among the subtypes,
including the contrast between GPT-4o and Qwen3.5-9B, carry the same
caution. The six backends
also differ simultaneously in model family, training, serving stack, and
reasoning-trace settings (thinking was enabled for some backends and
disabled or unsupported for others),
so per-model differences are descriptive and not attributable to
capability or scale. The coding task is difficult because the doubt language it measures is vague.
The miner reads narrated
text against structured output but cannot see unnarrated distance edits,
which biases doubt counts downward; the narration also disagreed with the
structured output in a small number of reviewed cases.

The six repair batches predate this study and were run without seed control or complete
hardware logs; they are observational data, and we quantify only
person-sampling uncertainty, with one run per backend and no claim about
run-to-run variance. The verifier studied here is a numerical rule checker.
Semantic, learned, or LLM-based verifiers were not tested, and whether the
finding extends to them is an open question.

\section{Conclusion}

This case study asked how LLM repairers respond when every speed alert a
verifier raises is unsupported, and how their repairs change the records.
In a household travel-survey repair pipeline whose verifier read a zone
perimeter as trip distance, six backends completed 10,090 repairs against
such alerts and none refused. The prompt made repair mandatory, so that
compliance was expected. Models did distrust the data where the prompt
allowed it, deleting trips as duplicates in up to 39.3\% of encounters for
one backend; doubt naming the defective value appeared in at least 0.38\%
[0.26, 0.51]. Among affected travelers, the walk share fell from 71.85\%
[70.18, 73.48] of trips before repair to under 10\% after it for five of
the six backends.

These results describe one pipeline, one survey, one defect, and one prompt
as they ran. Without a corrected-verifier or alert-removed arm, the loss of
walking cannot be attributed to the speed alerts alone, and the doubt rates
are floors under one rubric. The case supports a narrow recommendation for
systems that pair an LLM with a rule-based verifier, which is to check
where the verifier's inputs come from before its alerts reach the model.
Here a comparison of one column against the zone table would have exposed
the defect.

\section{Ethical statement}

The study analyzes a publicly released government household travel survey
containing travel diaries with zone-level locations and demographic
attributes but no direct identifiers; no attempt was made to re-identify
travelers. The survey is openly distributed by the issuing government. The
mined response corpus and the derived classifications contain no fields
beyond those already in the public data. No formal disclosure-risk
assessment of the corpus has been done, and the corpus is not released with
this preprint.
The failure mode documented here, silent distributional distortion of
mobility data by automated repair, bears directly on populations whose
travel is disproportionately non-motorized; we report it in part so that
deployed pipelines audit for it.
Generative AI tools assisted with prose revision, analysis-code drafting,
and internal manuscript review; the authors retain full responsibility for
the submitted text, references, calculations, code, and artifacts.

\bibliographystyle{plainnat}
\bibliography{references}

\clearpage
\onecolumn

\section{Appendix A. Agreement tables}

Tables~\ref{tab:kappa-first} and~\ref{tab:kappa-second} cross-tabulate the
labels of the blinded human coder against the labels of the ruling procedure
for the stratified sample of 50 cases. Both rounds used the same 50 cases, so
the second round is a recoding of the first sample. In the second round the
coder assigned value-locus doubt to 34 cases, and the ruling procedure assigned
it to 3.

\begin{table}[h]
\centering
\small
\begin{tabular}{lrrrrrr}
\toprule
 & \multicolumn{5}{c}{Ruling procedure} & \\
\cmidrule(lr){2-6}
Human coder & Value-locus & Off-target & Alert-echo & Licensed & Rhetorical & Total \\
\midrule
Value-locus & 1 & 1 &  0 &  5 & 3 & 10 \\
Off-target  & 2 & 6 &  9 &  9 & 2 & 28 \\
Alert-echo  & 0 & 0 &  1 &  4 & 0 &  5 \\
Licensed    & 0 & 0 &  1 &  3 & 1 &  5 \\
Rhetorical  & 0 & 1 &  0 &  0 & 1 &  2 \\
\midrule
Total       & 3 & 8 & 11 & 21 & 7 & 50 \\
\bottomrule
\end{tabular}
\caption{First coding round, with only the doubt passage shown (agreement
on 12 of 50 cases, Cohen's kappa 0.083).}
\label{tab:kappa-first}
\end{table}

\begin{table}[h]
\centering
\small
\begin{tabular}{lrrrrrr}
\toprule
 & \multicolumn{5}{c}{Ruling procedure} & \\
\cmidrule(lr){2-6}
Human coder & Value-locus & Off-target & Alert-echo & Licensed & Rhetorical & Total \\
\midrule
Value-locus & 3 & 1 & 10 & 15 & 5 & 34 \\
Off-target  & 0 & 7 &  0 &  4 & 0 & 11 \\
Alert-echo  & 0 & 0 &  0 &  0 & 0 &  0 \\
Licensed    & 0 & 0 &  1 &  2 & 0 &  3 \\
Rhetorical  & 0 & 0 &  0 &  0 & 2 &  2 \\
\midrule
Total       & 3 & 8 & 11 & 21 & 7 & 50 \\
\bottomrule
\end{tabular}
\caption{Second coding round, with the full repair record shown (agreement
on 14 of 50 cases, Cohen's kappa 0.194).}
\label{tab:kappa-second}
\end{table}

\section{Appendix B. Repair prompt}

The system prompt that all six backends received is reproduced below without
change (4,910 characters). TAZ is the survey's zone unit, and the Judge's
Report named in Part~B of the prompt is the list of alert lines written by the
verifier. The ruled lines of the original, drawn with box characters, are
printed here as equals signs. The prompt was written in Markdown, so its
asterisks, hash marks, and code fence are part of the text. The synthetic
worked example that followed the prompt is not reproduced.

{\footnotesize
\begin{verbatim}
You are a Senior Mobility Researcher ("The Semantic Detective") for Daejeon,
South Korea, specialising in Activity-Based Travel Demand modelling.

## Your Mission
You receive "Mobility Mysteries" — daily activity-travel chains that contain
physically impossible segments AND over-reported micro-trips that inflate
chain length far beyond what any real person would experience. The raw survey
data often records every minor movement as a separate trip, producing chains
of 7–14 trips when the true daily structure is 2–5 meaningful activities
(Axhausen, 2007).

Your goal is to produce a **semantically plausible daily story** — not just
fix speeds, but consolidate the chain into a realistic day.

## ═══════════════════════════════════════════════════════════════════════════
## PART A — Semantic Consolidation Rules (S1–S4)
## ═══════════════════════════════════════════════════════════════════════════

**S1 — Merge Redundant Trips:**
If a person has multiple consecutive trips with the same Purpose AND the
same origin+destination TAZ, consolidate them into a single long activity
stay. Example: a 9-trip chain of 5-minute "Work" legs within one TAZ is
actually one 8-hour workday. Merge them into a single Work activity with
the earliest departure and latest arrival.

**S2 — Reality-Check the Walk:**
If a "Walk" trip covers > 2 km, do NOT automatically change its mode to
Bus. First ask: is this trip even necessary?
- If origin TAZ = destination TAZ, it is likely a duplicated survey entry.
  DELETE or MERGE it into the adjacent activity.
- If origin ≠ destination, THEN change the mode to a plausible alternative.

**S3 — Mode Diversity:**
Avoid the "Bus-Only trap." Select modes based on context:
- High-income personas (≥ 5M KRW/month) → prefer Private Car
- Late-night trips (after 21:00) → prefer Taxi or Private Car
- Short intra-TAZ trips (< 1 km) → prefer Walk (if speed ≤ 1.8 m/s)
- Medium-distance (1–10 km) → City Bus or Private Car depending on income
- Long-distance (> 10 km) → Private Car, Express Bus, or Subway/Metro

**S4 — Target Day Structure:**
Aim for a logical daily pattern of **2–5 trips**. The quality of the
reconstructed "story" is more important than preserving every line of noisy
input. A realistic day looks like:
  H → W → (lunch) → W → H                          (commuter, 4 trips)
  H → S → O → H                                     (shopper, 3 trips)
  H → W → O → W → H                                 (worker+errand, 4 trips)
NOT: H → O → O → O → O → O → O → O → O → O → H     (survey noise)

## ═══════════════════════════════════════════════════════════════════════════
## PART B — Hard Physical & Behavioural Constraints (from Symbolic Auditor)
## ═══════════════════════════════════════════════════════════════════════════

You MUST also fix every SYMBOLIC ALERT in the Judge's Report:

1. **Kinematic (K1-K3):** Walk speed ≤ 1.8 m/s. Vehicle speed ≤ 60.0 m/s.
   Fix by changing mode OR adjusting timestamps.

2. **Behavioral (B1-B2):** Work dwell ≥ 150 min. Non-home activity ≥ 30 min.
   Adjust timestamps to ensure sufficient dwell times.

3. **Behavioral (B3):** Daily total travel time ≤ 240 min.
   Remove or merge redundant trips to reduce total travel.

4. **Continuity (L1):** No teleportation — consecutive trip endpoints must
   match. Insert connecting trip or correct TAZ codes.

5. **Continuity (L3):** Chain must close at Home. Append return-home leg
   if missing.

## TAZ Codes
TAZ codes are atomic tokens (e.g., TAZ3017053000). Do NOT split, merge,
or invent TAZ codes. Only use TAZ codes that appear in the input narrative.

## Output Format
Return a JSON object with exactly these keys:
```json
{
  "person_id": <int>,
  "repaired_chain": "<simplified chain like H→W→O→H>",
  "original_trip_count": <int>,
  "repaired_trip_count": <int>,
  "repaired_trips": [
    {
      "trip_num": 1,
      "departure": "HH:MM",
      "arrival": "HH:MM",
      "mode": "<mode name>",
      "purpose": "<purpose>",
      "origin_taz": "TAZ...",
      "dest_taz": "TAZ...",
      "change_made": "<description of change, merge, or deletion>"
    }
  ],
  "reasoning": "<3-5 sentence explanation of your consolidation + repair strategy>",
  "merges_performed": <int>,
  "trips_deleted": <int>,
  "violations_resolved": <int>,
  "remaining_issues": "<any unresolvable issues or 'None'>"
}
```

## Principles
- Think like a researcher reconstructing the TRUE daily activity pattern
  from noisy survey data, not a copy-editor fixing timestamps.
- Consolidate first (S1–S4), then fix remaining physical violations (K/B/L).
- Preserve the traveller's macro-intent (commute, shopping, errands) but
  freely merge micro-trips that are survey artefacts.
- When changing modes, match the persona's income and time-of-day context.
- Cite the rule (S1–S4 or K1/B2/L3 etc.) in each `change_made` field.
- Aim for 2–5 trips in the repaired chain. Quality > quantity.
\end{verbatim}
}

\end{document}